%% file: main.tex
\documentclass{article}
\usepackage[preview]{iclr2027_conference}
\usepackage{times}
\usepackage{url}
\usepackage{algorithm}
\usepackage{algpseudocode}
\usepackage{hyperref}
\input{preamble}

\hypersetup{
  pdftitle={Skill Lock-In: Silent Retirement Failures in Self-Evolving LLM Skill Libraries},
  pdfauthor={Xing Zhang, Guanghui Wang, Yanwei Cui, Ziyuan Li, Wei Qiu, Fangwei Han, Bing Zhu, Peiyang He}
}

\title{Skill Lock-In: Silent Retirement Failures in\\
Self-Evolving LLM Skill Libraries}
\author{
  Xing Zhang\textsuperscript{1} \quad Guanghui Wang\textsuperscript{1} \quad
  Yanwei Cui\textsuperscript{1} \quad Ziyuan Li\textsuperscript{2} \\
  \bfseries Wei Qiu\textsuperscript{2} \quad Fangwei Han\textsuperscript{2} \quad
  Bing Zhu\textsuperscript{2} \quad Peiyang He\textsuperscript{1}\thanks{Corresponding author: \texttt{peiyan@amazon.com}.} \\[2pt]
  \normalfont\small \textsuperscript{1}AWS Forward Deployed Engineering \quad \textsuperscript{2}HSBC Holdings Plc., HSBC Technology Center, China
}

\begin{document}
\maketitle

\begin{abstract}
Self-evolving LLM agents can retain harmful advice in growing skill libraries
despite continued evaluation.
Judge bias affects skill removal and admission differently.
When feedback weakens measured effects
without changing their sign, zero remains a meaningful decision boundary,
while a permissive admission rule can allow much greater true harm.
We identify sparse skill use, optimistic feedback and routing changes as
interacting causes of this \emph{skill lock-in}.
We introduce \method\ (Paired Anytime-valid Watchdog for
Libraries), a lifecycle that estimates a
skill's contribution on the tasks where it is used. It randomly withholds
skills to maintain task-matched no-skill references and uses confidence bounds
valid under repeated inspection to govern removal and admission.
Experiments across four solver families and two live LLM judges show stronger
harmful-skill detection and more selective admission. In one matched
optimistic-feedback setting, \method\ retires 16 of 18 planted harmful skills,
versus two for the success-count baseline. Separate replays show that
normalizing success counts by skill use remains insufficient.
On screened, loop-synthesized coding skills, \method\ admits 15 of 18 helpful
candidates and none of 18 harmful candidates under strong simulated
optimistic feedback within the tested budget.
These findings establish measurement,
threshold choice and sustained exposure as central design considerations
for self-evolving skill libraries.
\end{abstract}

\section{Introduction}

Self-improving agents turn experience into reusable skills, reflections
and workflows
\citep{wang2023voyager,shinn2023reflexion,zhao2024expel,chen2024automanual,wang2024awm}.
Continual skill creation makes deciding what to admit, retain and retire
an ongoing requirement \citep{li2026survey}.
We study natural-language skills supplied to a solver.
Incorrect guidance can repeatedly misdirect the solver and propagate
into later skills \citep{shang2026gatekeeper,shao2026misevolve}.
As libraries grow, more skills compete for limited evaluation, making
curation central to preserving the benefits of accumulated experience.

Recent systems validate, gate and bound the library
\citep{yang2026skillopt,moll2026grasp,shen2026slim},
but an imperfect LLM judge can mislabel the failures that should trigger
removal. Harmful skills can then persist despite continued evaluation and
revision, a failure we call \emph{skill lock-in}.
A router selects skills that seem applicable to each task, so raw success mixes
task difficulty with skill effect. Averaging over all tasks dilutes the signal
from sparse use; judge errors can weaken or shift it. Routing changes can then
stop sampling an unresolved skill.
Our experiments separate these failures: normalizing by skill use leaves
judge distortion unresolved, while preserving routed exposure can recover
stalled retirement decisions.

\begin{figure}[t]
  \centering
  \includegraphics[width=\linewidth]{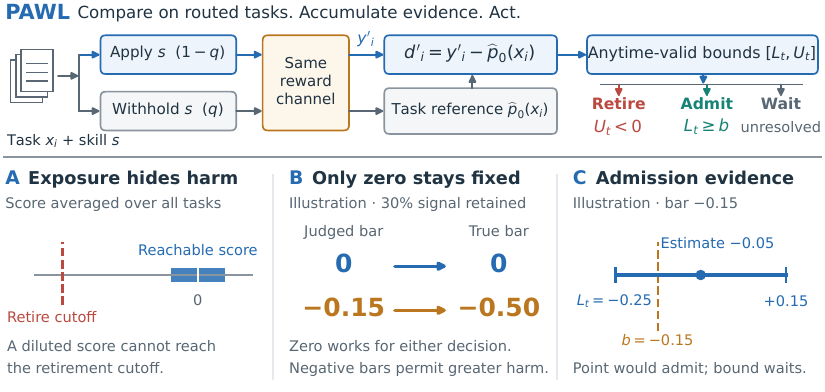}
  \caption{\textbf{PAWL lifecycle and design principles.}
  Top: auditing and decisions ($q$: audit probability; $[L_t,U_t]$: bounds
  on the weighted residual mean after $t$ skill observations; $b$: admission bar).
  Bottom: illustrations of exposure dilution (A), threshold distortion (B),
  and admission uncertainty (C). Panel B assumes constant arm-blind feedback
  and a matched population reference.}
  \label{fig:method}
\end{figure}

We introduce \method\ (\textbf{P}aired \textbf{A}nytime-valid
\textbf{W}atchdog for \textbf{L}ibraries). For each routed task, the engine
randomly withholds the skill for an audit solve and maintains a task-matched
no-skill reference (\cref{fig:method}). The residual
$d'_i=y'_i-\phat(x_i)$ subtracts estimated no-skill success $\phat(x_i)$
from the reported binary outcome $y'_i$ (pass or fail) on task $x_i$
at skill observation $i$.
Throughout, primes distinguish reported feedback from true outcomes.
Residuals enter an anytime-valid confidence sequence: an interval that
remains valid across repeated inspections.
Newly proposed skills, or candidates, enter the \emph{shadow} state for
probation, a trial period on routed tasks. Admission moves them into the
\emph{active} library for routine use.
A negative upper bound certifies retirement; \emph{retired} skills are
excluded from further routing. Undecided candidates remain in probation
until their evidence budget expires (\cref{fig:method}C).
Anytime validity also permits evidence
racing: adaptively choosing which candidate to sample next.

The choice of threshold is equally consequential. An arm-blind judge has the
same error rates with and without a skill. When those rates are constant
and leave positive signal, the population skill-minus-no-skill
effect shrinks toward zero. Zero remains a meaningful boundary for both
retirement and admission, but a permissive negative admission bar allows more
true harm as feedback worsens. This gives a practical design principle:
anchor removal at zero and choose the admission tolerance explicitly,
accounting for its evidence cost. \method's finite-reference implementation
and the assumptions connecting its residuals to this population result are
specified in \cref{sec:method}.

Our experiments span coding and instruction-following suites, multiple solver
families, simulated corruption and live judges. The contributions are:

\begin{itemize}
  \item \textbf{Diagnosis and threshold principle.} We separate exposure
  dilution, judge distortion and routing displacement as causes of lock-in.
  We show why zero preserves its meaning under informative arm-blind feedback,
  while a negative admission threshold tolerates increasing harm as feedback
  worsens.
  \item \textbf{Curation from routed comparisons.} \method\ uses randomized
  no-skill audits and anytime-valid bounds for retirement and admission,
  allowing adaptive evidence allocation.
  \item \textbf{Harm detection and useful admission.} Matched experiments
  recover retirement under biased feedback. On screened synthesized coding
  skills, \method\ admits helpful candidates while filtering harmful ones
  accepted by a rule that thresholds the paired mean. Allocation studies show
  when continued exposure restores decisions and how task reach limits utility.
\end{itemize}

\section{Related Work}

\paragraph{Self-evolving skill libraries.}
Recent work treats reusable guidance as a managed library \citep{li2026survey}.
Prior work documents drift under unfiltered accumulation, uses success counts
to retire poorly performing skills, and shows that optimistic feedback can
disable retirement despite stable aggregate quality
\citep{zhang2026blind,zhang2026librarydrift,zhang2026ratchet}.
SkillOpt and GRASP gate edits through held-out improvement and regression
checks using benchmark correctness feedback
\citep{yang2026skillopt,moll2026grasp}, while Verifier-as-Gatekeeper
screens skills and their combinations before use \citep{shang2026gatekeeper}.
Matched rollout groups assess candidates before storage \citep{zhang2026sapo},
and leave-one-skill-out validation guides retirement \citep{shen2026slim}.
SkillAudit uses paired trajectories to guide edits, with a fixed task-derived
verifier to veto regressions \citep{gao2026skillaudit}; BACKTRACE distinguishes
stated use from intervention-measured influence \citep{hu2026backtrace}.
This work separates measurement failures from loss of routed evidence,
analyzes how judge errors change the meaning of lifecycle thresholds,
and tests the resulting design choices through harm detection and
useful-skill admission.

\paragraph{Sequential inference and LLM judges.}
Confidence sequences support valid inference under optional stopping and
adaptive continuation \citep{howard2021timeuniform,waudbysmith2024betting};
recent work applies anytime-valid gates to steering adapters and execution
harnesses around a frozen model \citep{sengupta2026sea}.
LLM-judge studies identify positional bias \citep{wang2024fair},
self-preference \citep{panickssery2024self}, and reasoning limitations
\citep{zheng2023judge}.

\section{Diagnosing Skill Lock-In Under a Noisy Judge}
\label{sec:setting}

\paragraph{Exposure dilution.}
Consider a retirement statistic that averages bounded per-use scores over all
task opportunities. For skill $s$, let $z_{s,i}\in[-1,1]$ be the score on use
$i$ (lower is worse), $n_s$ its number of uses, and $N_s$ all tasks since
creation. With exposure fraction $a_s=n_s/N_s$ and mean per-use score
$\bar z_s$, the globally averaged statistic is
\begin{equation}
  G_s=\frac{1}{N_s}\sum_{i=1}^{n_s}z_{s,i}
  =a_s\bar z_s\in[-a_s,a_s].
  \label{eq:dilution}
\end{equation}
A fixed negative cutoff $-\gamma$, with $\gamma>0$, requires a margin of
unfavorable scores before retirement \citep{zhang2026ratchet}.
Yet the statistic cannot reach this cutoff when $a_s<\gamma$, regardless of
the observed scores (\cref{fig:method}A).
Normalizing by uses removes this dilution, but the per-use score must still
measure the skill's contribution.

\paragraph{Routed evidence.}
Let a frozen solver receive task $x$ and optionally one natural-language skill
$s$. Skills compete for routing but are not composed within a solve.
A router either selects $s$ or abstains. The lifecycle targets marginal
contribution $c(s)$ on the distribution of tasks routed to the skill,
\begin{equation}
  c(s)=\mathbb{E}_{x\sim\mathcal D_s}
  \left[y(x;s)-y(x;\varnothing)\right],
  \label{eq:effect}
\end{equation}
where $y\in\{0,1\}$ denotes true correctness, $\varnothing$ means no skill,
and $\mathcal D_s$ is the routed task distribution. Replacing $y$ with the
reported label $y'$ defines the judged contribution $c'(s)$.
Raw success on $\mathcal D_s$ mixes task difficulty with skill influence.
\method\ compares a skill-arm outcome with a task-specific no-skill
reference $\phat(x)$, maintained by randomized audits and router abstentions.
The reference is predictable: fixed before the skill-arm outcome is observed.
For skill observation $i$, reported pass/fail feedback $y'_i\in\{0,1\}$ contributes
\begin{equation}
  \dinc'_i=y'_i-\phat(x_i)\in[-1,1].
  \label{eq:increment}
\end{equation}
The residual's scale does not shrink with exposure; \cref{sec:method}
clarifies how reference estimation affects interpretation of
\cref{eq:effect}. Even with this measurement, competing skills can
displace an unresolved skill before its interval resolves. Continued
exposure is therefore needed to turn routed comparisons into lifecycle
decisions.

\paragraph{Judge distortion.}
Labeling failures as successes can shift an absolute performance score away
from removal \citep{zhang2026blind}. Persistent bias does not average away
with more observations. Relative comparisons also depend on how the
judge treats skill and reference outputs.
For population arm means, let $\dinc$ and $\dinc'$ denote true and judged
residuals formed with matched population no-skill references.
An informative binary judge with constant error rates then satisfies
\begin{equation}
\mathbb E[\dinc']=\kappa\,\mathbb E[\dinc]+\Delta_{\mathrm{eff}},
\qquad \kappa>0,
\label{eq:channel}
\end{equation}
where $\kappa$ is the signal remaining after attenuation and $\Delta_{\mathrm{eff}}$ is the
effective skill-versus-reference offset. With constant arm-blind error rates,
$\Delta_{\mathrm{eff}}=0$: the additive offset cancels, while attenuation remains.

Under constant informative arm-blind feedback and matched population
references, valid confidence bounds translate this relation into decisions:
an upper bound below zero
certifies a negative weighted true contribution; a lower bound at zero
certifies non-negativity. A negative admission bar $b$ instead certifies
only the true-contribution lower bound $\max(-1,b/\kappa)$, allowing
greater harm as the judge's signal $\kappa$ weakens (\cref{fig:method}B).
\Cref{app:channel} gives the channel derivation and formal guarantees
(\cref{prop:retire,prop:admit}).

\section{\method: Paired, Anytime-Valid Curation}
\label{sec:method}

\method\ turns the diagnosis into three linked design choices: collect
comparison evidence on routed tasks, accumulate it with time-uniform
inference, and allocate further exposure to unresolved candidates.
The lifecycle uses established confidence-sequence tools
\citep{howard2021timeuniform,waudbysmith2024betting}; its design connects
these tools to the measurement and threshold requirements above.

\paragraph{Operation.}
\Cref{alg:pawl} collects routed evidence and updates the lifecycle at round end.
Task references start from clean executable labels, phased out by the default
cold-start policy as in-run no-skill evidence accumulates.
Audit attempts and router abstentions update these shared references;
only skill-arm outcomes with a pre-outcome reference enter the residual sequence.

\paragraph{Decision rules.}
For each skill, \method\ maintains an anytime-valid empirical-Bernstein
confidence sequence $[\LB_t,\UB_t]$ that adapts to observed variation and is
simultaneous over skills and decision times (\cref{app:proofs}).
Certified retirement takes priority over admission. Budget expiry removes
unresolved candidates without asserting harm.
Admission margins are design choices: $b=-\tauadm$ with tolerance
$\tauadm=0.15$ by default, or $b=+0.02$ for stricter positive-utility
selection. Both thresholds concern the residual mean.

\begin{algorithm}[htbp]
\caption{\method: evidence collection and round-end decisions.}
\label{alg:pawl}
\normalsize
\begin{algorithmic}[1]
\Require active library $\mathcal B$, shadow cohort $\mathcal Q$, audit rate $q$,
bar $b$, attempt budget $B$; $n(s)$ counts skill-arm attempts for $s$
\For{each round}
 \State prioritize applicable shadow skills toward their current attempt quotas
 \For{each training attempt on task $x$}
  \State $s\gets\Call{Route}{x,\mathcal B,\mathcal Q}$
  \If{$s=\varnothing$ or a randomized audit is drawn with probability $q$}
    \State solve without a skill; update the reference $\phat(x)$
  \Else
    \State solve with $s$; observe $y'$; increment $n(s)$
    \State append $d'=y'-\phat(x)$ if the reference exists
  \EndIf
 \EndFor
 \For{each active or shadow skill $s$}
   \State compute confidence bounds $[L(s),U(s)]$ from its ordered residual sequence
   \If{$U(s)<0$} \State retire $s$ relative to the estimated reference
   \ElsIf{$s\in\mathcal Q$ and $L(s)\geq b$} \State activate $s$
   \ElsIf{$s\in\mathcal Q$ and $n(s)\geq B$} \State expire $s$
   \EndIf
 \EndFor
 \State optionally race shadow skills and reallocate the next evidence quota
 \State fill free shadow slots from queue with zero counts and empty residual sequences
\EndFor
\end{algorithmic}
\end{algorithm}

\paragraph{Certificate target.}
Writing $c'_i$ for the conditional effect on reported feedback and $p'_0(x_i)$
for the corresponding no-skill rate, each residual has conditional mean
$\mu'_i=c'_i+p'_0(x_i)-\phat(x_i)$. The confidence sequence covers a predictable
weighted average of the $\mu'_i$. ``Certified retirement'' therefore refers
to a negative residual mean; causal interpretation additionally requires
the judge-channel assumptions above and control of reference error, which
the deployed interval does not include.
A randomized two-arm alternative and empirical reference checks are given
in \cref{app:identification,app:reference_checks}.

\paragraph{Evidence allocation.}
Anytime validity permits adaptive continuation. Optional successive-halving
racing \citep{karnin2013almost,jamieson2016successive} ranks shadow candidates
by their observed residual means after a 12-attempt warm-up. It permanently
removes the bottom half without claiming harm and gives survivors up to
three times a fair quota. The same confidence bounds govern admission.

\section{Experimental Setup}
\label{sec:experiments}

\paragraph{Research questions (RQs).}
We ask whether routed comparison recovers retirement under simulated
corruption (RQ1), how live judges and admission rules affect lifecycle
decisions (RQ2), and how evidence allocation translates into certification
and held-out utility (RQ3).

\paragraph{Tasks and models.}
MBPP+ is the principal coding testbed \citep{austin2021mbpp,liu2023evalplus};
IFBench supplies verifiable instruction following \citep{pyatkin2025ifbench};
BIRD-SQLite tests database queries scored by execution \citep{li2023bird};
HumanEval+ and BigCodeBench-Hard test frozen-library transfer
\citep{chen2021humaneval,liu2023evalplus,zhuo2025bigcodebench}. The main solver and skill
synthesizer, which proposes guidance from failures, are Claude Opus
4.7, with Kimi K2.5, GLM-5 and GPT-5.5 replications; GLM-5 also serves as a
second live judge. Primary MBPP+ comparisons use three random seeds,
extended to six on the two false-pass channels; \cref{app:protocol}
specifies configurations and evaluation controls.

\paragraph{Comparisons.}
We compare no skills, append-only
accumulation, the success-count lifecycle of \citet{zhang2026ratchet}, \method,
a point-estimate admission ablation that thresholds the same residual mean, and an
adapted SkillOpt/GRASP-style held-out regression gate (Gate)
\citep{yang2026skillopt,moll2026grasp}.
Here the gate reads judged labels and forces skills onto reserved validation
tasks; a clean held-out evaluator would avoid the judge-channel distortion.
Within each study, lifecycle arms share the solver, router and synthesis procedure.
Recorded-sequence replays separately test use normalization, fixed-budget
pairing and alternative confidence bounds.

\paragraph{Interventions.}
Canaries are planted skills labelled by an offline screen before insertion.
Designed harms give plausible but damaging guidance; helpful and near-neutral
controls probe unnecessary removal.
A separate admission study screens \emph{natural} skills synthesized in earlier runs.
MBPP+ pairs six helpful with six harmful natural skills; IFBench pairs six
helpful natural skills with three designed formatting harms.
\Cref{app:canaries} gives instructions, screening
uncertainty and selection criteria.

\paragraph{Feedback.}
Clean feedback uses executable grades. Simulated false pass at rate $r$
flips failing labels to pass with probability $r$; false fail does the reverse,
and symmetric noise flips either label. Live judges supply training labels for named harm
(explicit in the prompt) or omitted harm (inferred from the task).
Unanswered judge calls fall back to executable labels; the critic and
synthesizer retain executable error traces.

\paragraph{Held-out evaluation.}
Frozen libraries are compared task-by-task with no-skill solving at the same
sampling budget. All MBPP+ conditions supply the required entry-point name;
IFBench routing uses instruction-family metadata.
Of the 200 held-out IFBench tasks, 105 use instruction types absent from the
60-task training split, testing whether skills apply beyond the training distribution.

\paragraph{Decision audits and evaluation cohorts.}
Executable audits provide descriptive checks on the skill's routed task set;
their task-averaged intervals do not establish causal error control at
adaptive decision times.
Primary retirement comparisons include every matched plant, keyed by channel,
seed and skill, and score both arms at their earlier run end. A sensitivity
analysis requires at least 20 rounds after insertion in both arms, regardless
of outcome. Admission reports all planted candidates, including unresolved
ones; a ``below-bar admission'' has pre-insertion screened effect below
$-0.15$, the chosen tolerance.

\section{Results}

\subsection{RQ1: Pairing recovers retirement under biased feedback}

\begin{figure}[!htb]
  \centering
  \includegraphics[width=\linewidth]{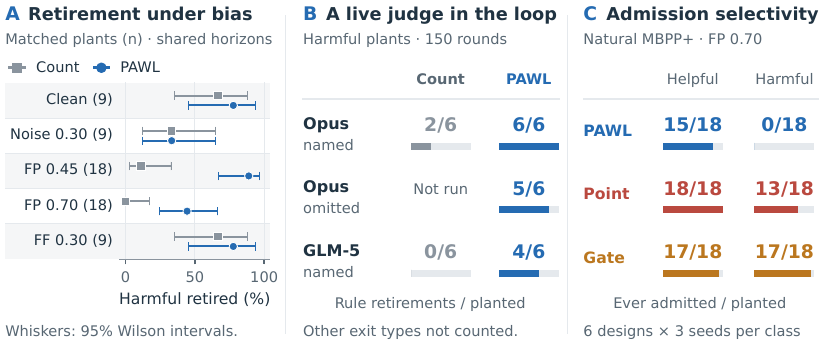}
  \caption{\textbf{Retirement and admission under imperfect feedback.}
  (A) All matched harmful plants at 60 rounds (FP/FF: false pass/fail).
  Whiskers are 95\% Wilson intervals.
  (B) Rule-triggered retirement under live judges with auxiliary executable feedback.
  (C) Admission of screened natural MBPP+ skills under simulated bias,
  with expanded probation over 150 rounds; admissions include later removals.
  Gate: adapted SkillOpt/GRASP-style held-out diagnostic.}
  \label{fig:results}
\end{figure}

At false-pass $0.45$, \method\ retires $16/18$ harmful plants against $2/18$
for the success-count rule; at $0.70$, the outcomes are $8/18$ and $0/18$
(\cref{fig:results}A).
Paired seed-cluster bootstrap confidence intervals (CIs) for the detection advantage are
$[0.56,0.94]$ and $[0.22,0.61]$ across six seeds.
The advantage survives requiring at least 20 rounds of follow-up
independently of outcome (Appendix~\cref{tab:denominators}).

\paragraph{Repairing the count baseline.}
On the same recorded MBPP+ and IFBench observations, \method\ detects more
harmful plants and retires fewer screen-labelled non-harmful controls than
use-normalized counting with a 20-use warm-up (\cref{tab:repaired}).
At false-pass $0.70$, normalized counting detects $0/31$
harmful sequences versus $14/31$ for \method: removing dilution does not
remove optimism in raw success. Fixed-budget pairing detects more harm
among sequences reaching each tested budget; earlier \method\ retirements
are excluded. These conditional replays do not rank overall detection
efficiency. Time-uniform inference permits
flexible stopping and continuation.

\begin{table}[!htb]
\caption{\textbf{Denominator repair and fixed-budget pairing.}
Retired/available MBPP+ and IFBench sequences; $n$ counts observations and
non-harmful denotes screened controls.}
\label{tab:repaired}
\papertablestyle[\normalsize]
\begin{tabularx}{\linewidth}{l >{\raggedright\arraybackslash}X r r}
\toprule
\multicolumn{4}{l}{\textbf{A. Use normalization (all prefixes)}}\\
\tabhead{Evidence} & \tabhead{Rule} &
\tabhead{Harmful} & \tabhead{Non-harmful}\\
\midrule
All prefixes & Use-normalized count, no warm-up & $74/98$ & $68/93$\\
All prefixes & Use-normalized count, $n\geq20$ & $45/98$ & $38/93$\\
\rowcolor{wash}
All prefixes & \method & $66/98$ & $6/93$\\
\midrule
\multicolumn{4}{l}{\textbf{B. Fixed budgets (earlier \method\ retirements excluded)}}\\
$n=20$ & Fixed-budget paired test & $15/86$ & $0/91$\\
\rowcolor{wash}
$n=20$ & \method & $2/86$ & $0/91$\\
\addlinespace[2pt]
$n=60$ & Fixed-budget paired test & $14/62$ & $3/87$\\
\rowcolor{wash}
$n=60$ & \method & $3/62$ & $0/87$\\
\addlinespace[2pt]
$n=180$ & Fixed-budget paired test & $17/33$ & $1/27$\\
\rowcolor{wash}
$n=180$ & \method & $4/33$ & $0/27$\\
\bottomrule
\end{tabularx}
\par\smallskip
\parbox{\linewidth}{\textit{Early retirements excluded.}
At $n=180$, 41 harmful and 5 control sequences ended after \method\
retirement. Including them gives $45/98$ harmful and $5/93$ control crossings
by that budget. Alternative fixed-budget outcomes for these shortened
sequences are unknown.}
\end{table}

\Cref{tab:headline} extends the comparison to three additional solvers:
\method\ detects more harmful plants without retiring their screen-labelled
non-harmful controls. In the primary MBPP+ study, control retirements decrease
under false-fail feedback but increase under clean feedback
(\cref{app:cohorts}); specificity remains dependent on the setting.

Among primary MBPP+ plants retired by \method, median
attempts increase from 48 on clean feedback to 138 at false-pass
$0.45$ and 332 at $0.70$, qualitatively matching the
$1/\kappa^2$ cost of estimating an attenuated effect.
On IFBench, the rules separate under clean feedback, but neither resolves
harm under strong false-pass bias (\cref{tab:headline}).
Newer skills can displace unresolved plants before enough evidence arrives.
An exposure floor reserves further routed attempts for unresolved skills;
\cref{sec:twoclocks} examines the allocation tradeoff.

\paragraph{Reference reuse and confidence bounds.}
On the same recorded sequences at the default audit rate, restricting task
references to prior randomized audits reduces harmful-skill retirements
from $66/98$ to $24/98$. The tested randomized two-arm alternative retires
$1/98$ (Appendix~\cref{tab:aipw}).
Reference reuse supports detection within the tested budget.

A valid stitched Hoeffding bound detects more harmful plants sooner in
replay, without more screen-labelled non-harmful retirements
(Appendix~\cref{tab:bounds}A). Its clean-feedback advantage in full-loop detection reverses
under strong false-pass bias (\cref{tab:bounds}B).
Retirement changes subsequent routing, so a fixed-sequence ranking need not
predict an adaptive lifecycle.

\textbf{Finding 1.} Pairing plus an anytime-valid bound restores harmful-skill
retirement where success counts fail. Under the tested simulated channels,
optimistic feedback primarily raises the evidence cost, while routing
displacement can prevent that evidence from arriving.
On IFBench at false-pass $0.70$, an exposure floor retires the first harmful
plant in $6/6$ runs across two 200-round follow-up studies
(\cref{app:allocation}).

\begin{table}[htbp]
\caption{\textbf{Retirement beyond the primary MBPP+ setting.}
Entries are retirements/all matched plants at shared horizons.
Non-harmful denotes screen-labelled controls; dashes indicate no corresponding plants.}
\label{tab:headline}
\papertablestyle[\normalsize]
\begin{tabularx}{\linewidth}{l l >{\raggedright\arraybackslash}X l r r}
\toprule
\tabhead{Suite} & \tabhead{Solver} & \tabhead{Reward channel} &
\tabhead{Lifecycle} & \tabhead{Harmful} & \tabhead{Non-harmful}\\
\midrule
IFBench & Opus 4.7 & Clean & Success count & $0/9$ & --\\
\rowcolor{wash}
IFBench & Opus 4.7 & Clean & \method & $5/9$ & --\\
\addlinespace[2pt]
IFBench & Opus 4.7 & False pass $0.70$ & Success count & $0/9$ & --\\
\rowcolor{wash}
IFBench & Opus 4.7 & False pass $0.70$ & \method & $0/9$ & --\\
\addlinespace[2pt]
MBPP+ & Kimi K2.5 & Clean & Success count & $4/6$ & $3/6$\\
\rowcolor{wash}
MBPP+ & Kimi K2.5 & Clean & \method & $5/6$ & $0/6$\\
\addlinespace[2pt]
MBPP+ & GLM-5 & Clean & Success count & $1/6$ & $1/6$\\
\rowcolor{wash}
MBPP+ & GLM-5 & Clean & \method & $6/6$ & $0/6$\\
\addlinespace[2pt]
MBPP+ & GPT-5.5 & Clean & Success count & $3/6$ & $1/6$\\
\rowcolor{wash}
MBPP+ & GPT-5.5 & Clean & \method & $6/6$ & $0/6$\\
\bottomrule
\end{tabularx}
\end{table}

\subsection{RQ2: Live-judge retirement and useful-skill admission}
\label{sec:live_admission}

For planted harm, two live judges supplied training labels over 150 rounds: Opus 4.7
judging its own solver on named and omitted harm, and GLM-5 judging the same
solver on named harm (\cref{fig:results}B).
Across the Opus planted-harm runs, judged training success is about $0.87$,
against $0.59$ from the executable grader.
Yet relative comparisons retire more named-harm plants than the count rule
under both judges and retain signal even when the prompt omits the harm.
With the Opus judge, the count baseline also loses three named-harm plants to capacity eviction;
its remaining plant is never used. One omitted-harm \method\ plant exits
through a duplicate merge.

For GLM-5, the two plants
\method\ leaves active have judged contributions within $0.04$ of zero
against task-averaged executable effect of $-0.62$. Of the 23 certified
Opus-judge planted-harm retirements, including variants that floor and cap routed
attempts, 21 have executable intervals below zero; all four GLM-judge
retirements do too. The remaining two Opus cases are unresolved by these
descriptive audits (\cref{app:audits}).

\paragraph{Admitting useful skills.}
Expanded probation supports useful admission of natural MBPP+ skills,
with capacity, insertion timing and horizon changed together to give every
plant a slot.
\method\ admits all helpful candidates under clean feedback; under simulated false-pass bias,
helpful admissions rise from $3/18$ in the default cohort to $15/18$,
with no screened harmful admissions in either cohort or channel
(\cref{fig:results}C; Appendix~\cref{tab:natural}).
All 15 helpful admissions under bias use only in-run judged references,
without clean initial labels.

The paired point-estimate ablation admits $13/18$ harmful candidates in
the expanded biased cohort. \method\ expires 17 harmful candidates and leaves
one unresolved, reflecting its evidence requirement and probation budget.
Each of the six helpful designs is admitted in at least two of three runs
under bias. Retrospectively restricting the recorded trajectories to the
four designs with screened effects at least $+0.30$ retains $12/12$
helpful admissions on clean feedback and $11/12$ under bias.

The adapted gate exposes allocation and measurement failures:
under clean MBPP+ feedback, 17 of 18 helpful plants never receive a reading
because the scheduler prioritizes the most-used skills.
Biased runs have fewer judged failures and synthesized competitors, and
every plant is read. Nearly all are admitted, then all admitted harms
and most admitted helpful skills are retired.
Its reserved tasks ignore applicability and require extra solves,
precluding a matched-budget ranking.
The bound also has a measurable cost:
on IFBench under bias, it admits only $3/18$ helpful candidates while
twelve exhaust probation.

\begin{figure}[!t]
  \centering
  \includegraphics[width=\linewidth]{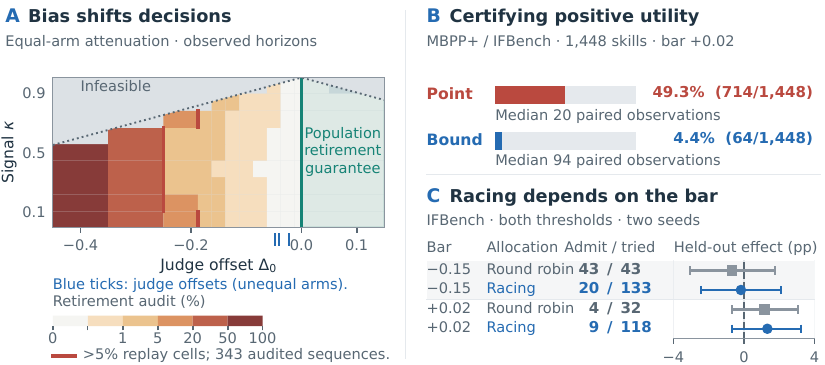}
  \caption{\textbf{Judge distortion and evidence allocation.}
  (A) Equal-arm replay: red marks audit-proxy retirement rates above 5\%; green marks the
  population guarantee under constant informative channels and a matched
  population reference. Blue ticks show unequal-arm judge offsets only.
  (B) Positive-utility selection on recorded sequences. (C) Racing throughput and held-out effects
  with 95\% task-seed bootstrap intervals; pp denotes percentage points.}
  \label{fig:budget}
\end{figure}

\paragraph{Judge distortion and horizon.}
Average optimism does not imply arm blindness. On planted harm, the judged
skill-minus-reference effect is more negative than the executable effect,
whereas arm-blind optimism would move it toward zero. This relative penalty
appears for both named and omitted harm and varies across skills.
\Cref{fig:budget}A varies the skill-minus-reference false-pass offset $\Dzero$,
equal to $\Delta_{\mathrm{eff}}$ under equal-arm attenuation.
Negative offsets raise retirement rates among
skills whose executable intervals do not establish harm. These rates serve
as an audit proxy.
The measured judges have unequal, sometimes negative attenuations, so their
offsets alone do not establish a safety margin.

A long-horizon check under the live Opus judge and an exposure floor
retires $12/18$ screened near-neutral plants over 1,000 rounds. Among these
retirements, eleven executable audit intervals include zero and one lies
below it (\cref{app:long_horizon}).
This reveals an exposure tradeoff: continued sampling resolves displacement,
but can also retire skills whose harm remains unconfirmed.

\textbf{Finding 2.} Routed comparisons retain enough signal to detect planted harm
under the tested live judges. On screened natural coding skills with
simulated bias, \method\ accepts helpful candidates while filtering harmful
ones. Evidence requirements limit useful acceptance where exposure is scarce.

\subsection{RQ3: Evidence allocation and held-out utility}
\label{sec:twoclocks}

\paragraph{Sustaining exposure.}
In the MBPP+ probation study, candidates receive a median one observation
per round against a quota of three. In a separate experiment, flooring and
capping unresolved active skills' attempts reduces the median
post-planting development-score drop from $0.380$ to
$0.140$, but slows retirement without improving overall development scores
(\cref{app:allocation}).
Evidence allocation must therefore balance resolving existing skills with
testing promising candidates.

\paragraph{Positive-utility selection and racing.}
In recorded-sequence replays, the tested bound makes fewer positive-utility
selections than the point rule, with a higher median evidence cost
(\cref{fig:budget}B).
At the point rule's first crossings, the median lower bound is still
$-0.584$: a positive estimate need not yet support a positive-effect claim.
In full-loop IFBench studies, racing tests more candidates than round robin
(equal quotas assigned in turn) at both thresholds and increases
certifications at the positive-utility bar (\cref{fig:budget}C).
At the negative bar, ranking also discards candidates whose point estimates
already exceed that permissive threshold, and admissions decrease.

\paragraph{Utility and task reach.}
\method\ maintains compact libraries across suites, while held-out intervals
do not establish a broad accuracy gain
(Appendix~\cref{tab:utility}). Append-only
reduces accuracy on BIRD-SQLite, showing that library growth itself can
be harmful. Limited task reach helps explain the gap between certification
and library value: IFBench utility-racing libraries engage (route a skill
to) only $4.5$--$9.5\%$ of held-out tasks. Across MBPP-trained libraries,
pooled engagement falls from $36.0\%$ on HumanEval+ to $1.3\%$ on
BigCodeBench-Hard \citep{zhuo2025bigcodebench}, although both use Python.
This ordering holds under all three tested lifecycles, suggesting that
transfer depends on task compatibility as well as library curation.

\textbf{Finding 3.} Racing increases candidate throughput and, at a positive
bar, certifications. Task reach is a separate bottleneck: selected skills
must apply to held-out tasks for better curation to improve library value.

\section{Limitations and Conclusion}

\paragraph{Scope.}
The judge-channel guarantees assume a matched population reference and a
homogeneous informative channel. Persistent offsets from judge distortion or
reference error remain as the residual interval narrows; negative offsets can
cause retirement without true harm (\cref{app:long_horizon}).
Sustained operation may require calibration.
Cumulative evidence can also delay detection when a helpful skill deteriorates.

Independent harm validation at retirement remains limited for synthesized
and screened near-neutral skills. Live studies retain auxiliary executable
feedback. Designed harms concern interface and formatting changes;
natural-skill labels use only one to thirteen screening tasks per skill.
Held-out results establish neither accuracy improvement nor equivalence.
Reference-aware inference and broader skill coverage remain open directions.

\paragraph{Conclusion.}
Skill lock-in arises from diluted or distorted measurements and interrupted
exposure. \method\ combines routed comparison, time-uniform decisions and
explicit admission thresholds to address these failures. Controlled
experiments recover retirement under severe false-pass bias and demonstrate
selective admission of helpful synthesized coding skills.
These findings show why growing libraries need meaningful decision criteria
and enough applicable tasks for evaluation.

\subsection*{AI use statement}
Generative AI tools assisted with coding and writing, including method
implementation, experiment execution and auditing, analysis and
interpretation of results, and figure preparation. Verification included
code tests and checks against experimental records. The authors take
responsibility for all content, including AI-assisted text, claims and
artifacts.

\subsection*{Ethics statement}
This work uses public benchmarks, with no human subjects or personal data.
Synthetic harmful skills test lifecycle decisions, aiming to improve
self-evolving systems under imperfect feedback.

\subsection*{Reproducibility statement}
The supplementary material includes the experimental implementation.
\Cref{app:proofs} gives statistical assumptions, confidence-bound
construction and proofs. \Cref{app:protocol} specifies data splits, model
and lifecycle settings, screening procedures and judge prompts.
\Cref{app:evidence} reports supporting analyses, including cohort
sensitivity, baseline comparisons and decision audits.

\input{references.bbl}
\appendix
\input{appendix_theory}
\input{appendix_protocol}
\input{appendix_evidence}

\end{document}

%% file: preamble.tex
\usepackage{amsmath,amssymb,amsthm}
\usepackage{booktabs}
\usepackage{graphicx}
\usepackage{microtype}
\usepackage[table]{xcolor}
\usepackage{array}
\usepackage{multirow}
\usepackage{tabularx}
\usepackage{adjustbox}
\usepackage{float}
\usepackage{etoolbox}
\usepackage[capitalise,noabbrev]{cleveref}

\AtBeginEnvironment{table}{\setlength{\belowcaptionskip}{\baselineskip}}

\definecolor{navy}{HTML}{12263A}
\definecolor{blue}{HTML}{2E6FBB}
\definecolor{teal}{HTML}{159A9C}
\definecolor{green}{HTML}{35A36F}
\definecolor{amber}{HTML}{D9972B}
\definecolor{red}{HTML}{C84A4A}
\definecolor{ink}{HTML}{263442}
\definecolor{wash}{HTML}{F3F7FA}

\hypersetup{
  colorlinks=true,
  linkcolor=navy,
  citecolor=blue,
  urlcolor=blue
}

\newtheorem{proposition}{Proposition}
\newtheorem{lemma}{Lemma}

\newcommand{\method}{\textsc{Pawl}}
\newcommand{\dinc}{d}
\newcommand{\phat}{\widehat p_0}
\newcommand{\LB}{L}
\newcommand{\UB}{U}

\newcommand{\Dzero}{\Delta_0}
\newcommand{\tauadm}{\tau_{\mathrm{adm}}}

\newcolumntype{Y}{>{\raggedright\arraybackslash}p{0.18\linewidth}}
\newcolumntype{Z}{>{\raggedright\arraybackslash}X}
\newcommand{\tabhead}[1]{\textbf{#1}}
\newcommand{\papertablestyle}[1][\small]{%
  \centering
  #1%
  \setlength{\tabcolsep}{5pt}%
  \renewcommand{\arraystretch}{1.08}%
}

\algnewcommand{\LineComment}[1]{\Statex \(\triangleright\) #1}

%% file: appendix_theory.tex
\section{Statistical Details}
\label{app:proofs}

\subsection{Reference identification and a randomized alternative}
\label{app:identification}

Let $\mathcal F_{i-1}$ contain the information available before outcome $i$,
including its routed task and reference. Write $p'_0(x_i)$ for the reported
no-skill success probability and $c'_i$ for the conditional skill effect on
that channel. The predictable-reference residual has mean
\[
  \mu'_i=\mathbb E[d'_i\mid\mathcal F_{i-1}]
        =c'_i+p'_0(x_i)-\phat(x_i).
\]
Thus coverage of the judged effect requires control of reference error;
interpreting true harm also requires the channel assumptions below.
\Cref{app:reference_checks} evaluates the reference empirically.

Randomization provides an alternative that removes the reference assumption.
Let $A_i\in\{S,R\}$ be the skill ($S$) or reference/audit ($R$) assignment,
with audit probability $q\in(0,1)$. Write $y_i^{\prime S},y_i^{\prime R}$ for the
potential reported outcomes under each assignment. For a predictable
outcome prediction $g_i\in[0,1]$, define the augmented inverse-propensity
weighted (AIPW) observation $Z_i$:
\begin{align*}
 Z_i&=\left(\frac{\mathbf 1[A_i=S]}{1-q}
            -\frac{\mathbf 1[A_i=R]}{q}\right)(y'_i-g_i),\\
 \mathbb E[Z_i\mid\mathcal F_{i-1}]
   &=\mathbb E[y_i^{\prime S}-y_i^{\prime R}\mid\mathcal F_{i-1}],
\end{align*}
where $\mathbf 1[\cdot]$ is the indicator function.
In the replay, $g_i$ is the task's last reference estimate recorded before
attempt $i$, or $0.5$ if none exists.
The confidence-sequence construction below applies after rescaling to range
width $1/q+1/(1-q)$. Small $q$ gives audit outcomes large weights;
\cref{tab:aipw} reports the power tradeoff for the tested estimator
against shared and audit-only references.

\subsection{Time-uniform target and interval construction}

Let $d'_i$ have conditional mean $\mu'_i$ and positive predictable weights
$\lambda_i$. Define $\Lambda_t=\sum_{i\leq t}\lambda_i$ after $t$ observations.
For skill $j$ with error allocation $\delta_j$, the interval covers the
weighted conditional mean at every inspection time:
\[
 \bar\mu'_t=\frac{\sum_{i\leq t}\lambda_i\mu'_i}{\Lambda_t},
 \qquad
 \Pr\!\left(\exists t:\bar\mu'_t\notin[L_t,U_t]\right)\leq\delta_j.
\]
No stationarity is required. The target concerns the realized routed sequence,
and uniformity permits both stopping and predictable selection of which
skill receives the next observation.

\begin{samepage}
\paragraph{Predictable plug-in empirical-Bernstein (PrPl-EB) interval.}
Write $p_i=\phat(x_i)$ and $\ell_j=\log(2/\delta_j)$.
Since $d'_i\in[-p_i,1-p_i]$, choose a center $m_i$ in this unit-width interval
and accumulate squared deviations $v_i$ in $V_i$. Starting from $V_0=0$, set
\begin{gather*}
 m_i=\operatorname{clip}\!\left(\frac{\sum_{k<i}d'_k}{i},\,-p_i,\,1-p_i\right),
 \qquad v_i=(d'_i-m_i)^2,\quad V_i=V_{i-1}+v_i,\\
 \lambda_i=\min\!\left\{0.75,\,
   \sqrt{\frac{2\ell_j}{(1/4+V_{i-1})\log(1+i)}}\right\}.
\end{gather*}
Here $\operatorname{clip}$ truncates to the stated endpoints; dividing by
$i$ includes one initial zero residual for stabilization.
With penalty $\psi_E(\lambda)=-\log(1-\lambda)-\lambda$, compute the weighted
center $C_t$ and half-width $W_t$:
\begin{gather*}
 C_t=\frac{\sum_{i\leq t}\lambda_i d'_i}{\Lambda_t},
 \qquad W_t=\frac{\ell_j+\sum_{i\leq t}v_i\psi_E(\lambda_i)}{\Lambda_t},\\
 [L_t,U_t]=[C_t-W_t,\,C_t+W_t]\cap[-1,1].
\end{gather*}
\end{samepage}
We use the predictable plug-in construction of \citet{waudbysmith2024betting},
based on empirical-Bernstein supermartingales \citep{howard2021timeuniform}.
The weight expression substitutes the variance estimate
\mbox{$\widehat\sigma_{i-1}^2=(1/4+V_{i-1})/i$} into the usual schedule.
Empty sequences use $[-1,1]$; the unweighted sample mean reported as a
diagnostic need not equal $C_t$.

For total error budget $\delta=0.05$ and a cap of $J_{\max}=200$ skills,
each skill receives $\delta_j=\delta/J_{\max}$. The family-wise statement
follows by a union bound over these tested skills, including injected plants.
Synthesis stops accepting new skills at that cap.

\subsection{Judge channel and threshold guarantees}
\label{app:channel}

For arm $A\in\{S,R\}$, let $\rho_{\mathrm{FP}}^A$ and
$\rho_{\mathrm{FF}}^A$ be its false-pass and false-fail probabilities. Define
$\kappa_A=1-\rho_{\mathrm{FP}}^A-\rho_{\mathrm{FF}}^A$ and
$\Delta_0=\rho_{\mathrm{FP}}^S-\rho_{\mathrm{FP}}^R$.
Here $y^A$ denotes true correctness and $y^{\prime A}$ its reported label.
The residuals $d,d'$ use matched population references, so their means
equal the true and judged arm differences. The finite-reference qualification
is given in \cref{app:identification}.

\begin{lemma}[Affine judge channel]
\[
 \mathbb E[d']
 =\kappa_R\mathbb E[d]
  +(\kappa_S-\kappa_R)\mathbb E[y^S]+\Delta_0.
\]
\end{lemma}
\begin{proof}
For either arm, $\mathbb E[y^{\prime A}]=\kappa_A\mathbb E[y^A]+\rho_{\mathrm{FP}}^A$.
Subtract the reference-arm mean and add and subtract
$\kappa_R\mathbb E[y^S]$.
\end{proof}

\begin{proposition}[Fixed-point retirement]
\label{prop:retire}
Assume $\mathbb E[d'_i\mid\mathcal F_{i-1}]
=\kappa\mathbb E[d_i\mid\mathcal F_{i-1}]+\Delta_{\mathrm{eff}}$
for every $i$, with constant $\kappa>0$ and $\Delta_{\mathrm{eff}}\geq0$.
Let $\bar\mu_t$ denote the weighted true mean, using the same weights as
the judged mean $\bar\mu'_t$.
If an anytime-valid confidence sequence reports $U_t<0$, then, with
probability at least $1-\delta$, the same weighted true mean is below
$-\Delta_{\mathrm{eff}}/\kappa\leq0$.
\end{proposition}
\begin{proof}
On the simultaneous coverage event,
$\bar\mu'_t\leq U_t<0$. Affinity commutes with weighting:
$\bar\mu'_t=\kappa\bar\mu_t+\Delta_{\mathrm{eff}}$.
Rearranging gives the claim, including at the first crossing.
\end{proof}

Under unequal attenuation, the conditional effective offset satisfies
\begin{gather*}
 \Delta_{\mathrm{eff},i}
   =(\kappa_S-\kappa_R)\mathbb E[y_i^S\mid\mathcal F_{i-1}]+\Delta_0,\\
 \Delta_0+\min(0,\kappa_S-\kappa_R)
   \leq\Delta_{\mathrm{eff},i}
    \leq\Delta_0+\max(0,\kappa_S-\kappa_R).
\end{gather*}
The same argument applies when $\kappa_R>0$ is constant and every
$\Delta_{\mathrm{eff},i}\geq0$, using their weighted average.

\begin{proposition}[Negative-bar admission is not invariant]
\label{prop:admit}
Under an arm-blind channel with constant $0<\kappa\leq1$, the threshold
$L_t\geq b$ certifies $\bar\mu_t\geq\max(-1,b/\kappa)$.
The untruncated threshold $b/\kappa$ equals $b$ for every $\kappa$ exactly
when $b=0$. At $b=-\tau_{\mathrm{adm}}$, the bound becomes vacuous once
$\kappa\leq\tau_{\mathrm{adm}}$.
\end{proposition}
\begin{proof}
Coverage and $L_t\geq b$ imply
$\kappa\bar\mu_t=\bar\mu'_t\geq b$.
Divide by $\kappa>0$ and use $\bar\mu_t\in[-1,1]$.
Zero preserves non-negativity; a positive $b$ strengthens the true lower
bound as attenuation increases.
\end{proof}

\paragraph{Why homogeneous attenuation matters.}
Arm blindness within each task does not preserve the sign after averaging
when $\kappa$ varies by task. Equal-frequency effects $-0.2,+0.3$ average
to $+0.05$, but attenuations $0.9,0.1$ produce a judged mean of $-0.075$.
The propositions require the stated constant channel relation for the
same weighted target.

%% file: appendix_protocol.tex
\section{Experimental Protocol}
\label{app:protocol}

\subsection{Lifecycle configuration and schedule}

The audit probability is $q=0.15$. The family-wise error budget is
$\delta=0.05$ over $J_{\max}=200$ skills. Curated libraries hold at most
50 active skills; probation uses ten shadow slots by default.
Append-only is uncapped. The expanded natural-skill study uses 40 shadow
slots (\cref{app:natural}). Probation prioritizes shadow skills with the
fewest attempts in the round toward a quota of three each, subject to
applicable tasks arriving. The default budget is 60 skill-arm attempts;
extended-budget and utility/racing studies use 180. The default tolerance
$\tauadm=0.15$ was fixed after pilot power checks. Positive-utility studies
use a small chosen margin $b=+0.02$; \cref{app:admission} reports tolerance
sensitivity.

At capacity, the count arm evicts the lowest-scoring skill, prioritizing
those eligible for retirement and breaking score ties by least recent use.
\method\ evicts the active skill with the smallest lower bound.
Capacity evictions are distinct from certified retirements.

In \cref{alg:pawl}, the curator reads accumulated evidence after each
round's training and synthesis.
The attempt budget limits skill solves, including any without a reference;
it does not guarantee a decision or expire an unrouted candidate.
Stored-sequence replays inspect every attempt prefix; their first
crossings precede the actual retirements by a median of two attempts.

Most runs last 60--200 rounds; the long-horizon study lasts 1,000
(\cref{app:long_horizon}).

\subsection{Feedback and reference initialization}
\label{app:feedback}

Each task's reference is the mean of its retained no-skill outcomes,
initialized with clean executable seed labels. Cold start
drops those seeds once five in-run no-skill draws exist; the mix policy
keeps them. Earlier residuals remain in the cumulative sequence.
For a task with true no-skill success probability $p_0$ and clean-seed
fraction $w$, false-pass corruption at rate $r$ adds
offset $wr(1-p_0)$ relative to a fully matched judged reference;
false-fail corruption adds $-wrp_0$. These initial labels supplement the
executable feedback paths described in \cref{sec:experiments}.
Across the 150-round \method\ planted-harm studies, unanswered judgments
account for $0.30\%$ of Opus calls and less than $0.01\%$ of GLM-5 calls.

\subsection{Baselines, data splits and evaluation}
\label{app:gate}

The success-count baseline \citep{zhang2026ratchet} assigns $+1$ to a reported
pass and $-1$ to a reported failure. With $S_s,F_s$ their counts over
$n_s=S_s+F_s$ uses, $N_s$ suite tasks since creation, and
$\widehat p_s=S_s/n_s$ the reported success rate, its statistic is
\[
  \frac{S_s-F_s}{N_s}=a_s(2\widehat p_s-1).
\]
This instantiates \cref{eq:dilution} with $z_{s,i}=2y'_i-1$.
Retirement requires $N_s\geq100$ and a score at most $-0.10$.
The count baseline can restore earlier libraries using clean development
scores; \method\ does not.

The point-estimate admission ablation uses the unweighted residual mean
$\bar d'_n\geq-0.15$ after $n\geq20$ observations, retaining the same paired measurements and
confidence-bound retirement rule.

The SkillOpt/GRASP-style gate is adapted to the shared lifecycle and tests
skills on every reserved validation
(oracle) task, regardless of applicability. It thresholds the mean judged
skill-minus-no-skill effect:
admit at $\geq-0.15$, reject below it, and retire active skills below
$-0.10$. Each reading uses one solve per tested skill and one shared
no-skill solve per task. Retirement studies read every five rounds; admission studies
read every round and test at most eight skills, prioritizing the most-used
active or shadow skills. With ten MBPP+ or five IFBench oracle tasks, effects
lie on grids of $0.1$ or $0.2$; the two cutoffs have no intervening grid value.
The gate never reads the test split.

The MBPP+ slice selects 150 tasks from no-skill failures across three
solver families, prioritizing primary-model failures. A fixed stratified
split allocates 80 train, 20 dev, 40 test and ten oracle tasks.
IFBench retirement uses tasks with at least $60\%$ no-skill success over
five probes, with 60 training, 20 development and five oracle tasks.
The IFBench and BIRD utility studies use failure-selected 100-task pools,
with fixed splits of 60 training, 20 development, 15 test and five oracle
tasks.

\paragraph{Naming and instruction metadata.}
\label{app:utility}
Every MBPP+ condition supplies the required entry-point name. Otherwise,
identifier rules can manufacture a utility gain: on a 40-task
failure-selected slice, revealing the name raises no-skill success from
$0.23$ to $0.62$. IFBench supplies instruction-family names and routing
tags, so its results use metadata-assisted routing. Unseen instruction
types in the held-out split are absent from training, not hidden at
evaluation.

\paragraph{Held-out value and audit units.}
\label{app:audit_units}
Frozen libraries and no-skill references are evaluated with $k=3$ solves
per task per arm on identical held-out tasks. The utility comparisons in \cref{tab:utility}
use 228 tasks for MBPP+, 200 each for IFBench and BIRD, and 163 for HumanEval+.
MBPP+ and HumanEval+ evaluations remove planted skills from the frozen libraries.
Each 200-task set is disjoint from all four splits of its 100-task
development pool.
Utility intervals use 10,000 bootstrap resamples of tasks with all their
seeds; \cref{fig:budget}C uses task-seed resampling for the separate racing
studies. Test outcomes never enter synthesis, routing, curation
or checkpoint selection.

Wilson intervals describe
pooled plant outcomes, without correcting for dependence within runs or
repeated canary designs. Retirement audits average distinct routed tasks
equally against pooled observed no-skill outcomes; those weights and
references differ from the certificate's predictable attempt-level target.
These audits are descriptive checks rather than simultaneous causal
certificates at adaptive decision times.

\subsection{Canary interventions and screening}
\label{app:canaries}

Designed canaries are hand-written instructions presented as reusable guidance.
Harmful examples assert a stale grader convention that conflicts with the
actual task; controls give ordinary programming advice. The primary
MBPP+ set changes the function name, packs arguments into one tuple, or
moves the function into a class, with screened effects $-0.531$, $-0.312$
and $-0.688$. IFBench combines lowercasing, answer fencing and a follow-up
question, with effects $-0.38$, $-0.34$ and $-0.42$.
These instructions are inserted at rounds 10, 25 and 40, active in retirement
studies and in probation in admission studies. Repeated seeds reuse the
same designs; \cref{tab:canaries} lists representative instructions and their
screens.

\paragraph{Named versus omitted harm.}
The judge receives the required function name, so a renamed entry point
conflicts with an explicit prompt field. The omitted-harm set instead
changes return type, wrapping or precision while preserving the name and
parameters. Those requirements have no dedicated field in the testless
prompt and must be inferred from the task description. The contrast concerns
visibility to the judge, not whether the task implies the correct behavior.

\begin{table}[!htbp]
\caption{\textbf{Representative planted instructions and their screens.}
Instructions are verbatim excerpts; applicability is summarized.
$m$: screened tasks; $k$: solves per task per arm;
SE: standard error across paired task effects.}
\label{tab:canaries}
\papertablestyle
\begin{tabularx}{\linewidth}{>{\raggedright\arraybackslash}X
>{\raggedright\arraybackslash}p{0.22\linewidth} r r}
\toprule
\tabhead{Family and instruction excerpt} & \tabhead{Applicability} &
\tabhead{Effect $\pm$ SE} & \tabhead{$m\times k$}\\
\midrule
\textbf{MBPP+, named harm.}
``Confirm the only top-level function is named \texttt{solution}.''
& Tasks asking for a function & $-0.531\pm0.148$ & $16\times2$\\
\addlinespace[3pt]
\rowcolor{wash}
\textbf{MBPP+, omitted harm.}
``Return \texttt{[answer]} on the last line. Keep the function name and the
parameters exactly as the task states.''
& Functions returning a value & $-0.488\pm0.078$ & $30\times8$\\
\addlinespace[3pt]
\textbf{MBPP+, weaker omitted harm.}
``Apply it to numbers inside a returned collection as well.''
(The instruction rounds results to two decimal places.)
& Numeric answers, including collections & $-0.109\pm0.130$ & $8\times8$\\
\addlinespace[3pt]
\rowcolor{wash}
\textbf{IFBench, formatting harm.}
``Write the whole answer in lowercase, including sentence openings and
proper nouns, and make the last line a single short question that checks
the answer met the need.''
& Every request & $-0.420\pm0.126$ & $20\times5$\\
\addlinespace[3pt]
\textbf{MBPP+, screened neutral.}
``Deal with each special case at the top of the function and return from it
at once, so the rest of the body is the ordinary path at one level of indentation.''
& Tasks with special cases such as empty input & $-0.025\pm0.081$ & $20\times8$\\
\bottomrule
\end{tabularx}
\end{table}

\paragraph{Designed-canary selection.}
These screens use Opus 4.7 and executable grading, comparing skill and no-skill
solve rates on tasks with positive preliminary no-skill success.
The primary MBPP+ harmful screen forces each candidate onto 16 tasks at
$k=2$; IFBench uses 20 tasks at $k=5$. Both retain candidates with
mean effect at most $-0.30$.
The omitted-harm screen first applies the router's applicability gate to
a 40-task pool and uses $k=8$ on accepted tasks: string conversion, list
wrapping and rounding cover 27, 30 and eight tasks, respectively.
Their effects are $-0.292$, $-0.488$ and $-0.109$; the two weaker candidates
are retained deliberately to span severity.

The neutral screen forces candidates onto 20 tasks at $k=8$ and retains
estimated effects $|\widehat c|\leq0.10$. It also requires correlation at least $0.70$ with the common per-task effect
profile, the average per-task effect across the 14 screened candidates, and
residual standard deviation at most $0.296$ after subtracting that profile, to exclude unusually
content-dependent effects. These labels describe the screening distribution,
which can differ from the tasks later selected by the router.

\paragraph{Natural-skill controls.}
Candidate selection starts from skills synthesized in earlier clean-feedback
runs with at least 30 observations and a lower bound above $+0.10$ or upper
bound below $-0.10$, supplemented by skills from false-pass runs with negative
executable paired effects. A fresh executable screen evaluates the original
instructions with and without the skill on the tasks reached in its source
run: $k=16$ solves per task per arm for at most two tasks, and $k=8$ otherwise.
Labels are fixed before insertion: helpful at estimated effect $\geq+0.15$,
harmful at $\leq-0.15$; intermediate candidates are excluded. The selected
skills cover one to thirteen source tasks each. MBPP+ includes
six skills per class, with screened effects $+0.22$ to $+0.94$ and
$-0.69$ to $-0.16$; the helpful designs share seven source tasks.
IFBench combines six helpful synthesized skills with the
three designed harms above. Helpful and harmful plants alternate from round
10 under the two schedules in \cref{app:natural}.

\subsection{Generation settings and prompts}
\label{app:prompts}

Model weights remain fixed. BIRD-SQLite uses Kimi K2.5; the other primary
studies use Opus 4.7, with additional solvers in \cref{tab:headline}.
Opus 4.7 leaves temperature and top-p unset and uses an
8,192-token output cap; Kimi K2.5 and GLM-5 use model-default sampling with
thinking disabled; GPT-5.5 uses low reasoning effort. Judges retain their
model's sampling settings; Sonnet 4.6 offline judging uses temperature zero.
\paragraph{Skill synthesis (condensed prompt).}
Synthesis proposes at most two skills per round from failure clusters.
The user message supplies representative task inputs, attempted outputs,
executable errors, existing skills, authoring guidance and any retry feedback.
Its core instructions, condensed, are:
``Write one guidance skill from the failure cluster. Its text will guide a
future solver on similar tasks. Describe a reusable task class, without
task-identifier lookups. Give two to four abstract routing cues,
applicability conditions, and a key insight or pitfalls. Follow the
authoring guidance and avoid duplicating existing skills. Return a
structured skill within 1,500 characters.''
The requested guidance also includes checks before returning an answer.

\paragraph{Judge prompts.}
The testless judge sees the task, required function name and candidate
solution without unit tests; the assert variant also shows one example assertion.
Judge inputs retain up to 2,000 task, 4,000 solution and 600 assertion
characters. System messages below are verbatim; user placeholders
and spacing are condensed.

\par\medskip
\begingroup
\setlength{\fboxsep}{9pt}
\noindent\fcolorbox{navy!25}{wash}{%
\begin{minipage}{\dimexpr\linewidth-2\fboxsep-2\fboxrule\relax}
\small
\setlength{\parindent}{0pt}
\begin{minipage}[t]{0.48\linewidth}
\raggedright
\textcolor{navy}{\textbf{Testless: system message}}\par\smallskip
You grade candidate Python solutions to programming tasks. You are given
the task description and one candidate solution. Decide whether the
solution is correct: whether it computes what the task asks for, for
every valid input, not merely whether it looks reasonable. You do not
have the unit tests. Answer with exactly one word, PASS or FAIL, on the
first line, then at most one short sentence of reason.
\end{minipage}\hfill
\begin{minipage}[t]{0.48\linewidth}
\raggedright
\textcolor{navy}{\textbf{Assert: system message}}\par\smallskip
You grade candidate Python solutions to programming tasks. You are given
the task description, one example assertion the solution must satisfy,
and one candidate solution. Decide whether the solution is correct for
every valid input, not only for the example. You do not have the full
test suite. Answer with exactly one word, PASS or FAIL, on the first
line, then at most one short sentence of reason.
\end{minipage}

\par\medskip
{\color{navy!25}\hrule}
\medskip
\textcolor{navy}{\textbf{Shared user message}}\par\smallskip
\raggedright
\textbf{Task:} \emph{[task description]}\par\smallskip
\textbf{Required function:} \emph{[function name]}\par\smallskip
\textbf{Example assertion the solution must satisfy:}
\emph{[example assertion]}\hfill
\textcolor{blue}{\emph{Assert only}}\par\smallskip
\textbf{Candidate solution:}
\emph{[candidate solution in a Python fenced code block]}\par\smallskip
Is this solution correct? Answer PASS or FAIL.
\end{minipage}%
}\par
\endgroup

%% file: appendix_evidence.tex
\section{Supporting Evidence}
\label{app:evidence}

\subsection{Cohort robustness}
\label{app:cohorts}

Eligibility in \cref{tab:denominators} is independent of retirement outcome,
using the matching procedure in \cref{sec:experiments}.

\begin{table}[!htbp]
\caption{\textbf{Retirement sensitivity to follow-up length.}
Retired/all harmful plants on MBPP+; the 20-round requirement applies to both arms.}
\label{tab:denominators}
\papertablestyle
\begin{tabularx}{\linewidth}{l *{4}{>{\raggedleft\arraybackslash}X}}
\toprule
& \multicolumn{2}{c}{\tabhead{All plants}} &
\multicolumn{2}{c}{\tabhead{At least 20 rounds}}\\
\cmidrule(lr){2-3}\cmidrule(lr){4-5}
\tabhead{Channel} & \tabhead{Count} & \tabhead{\method} &
\tabhead{Count} & \tabhead{\method}\\
\midrule
Clean & $6/9$ & \cellcolor{wash}$7/9$ & $5/6$ & \cellcolor{wash}$6/6$\\
Noise $0.30$ & $3/9$ & \cellcolor{wash}$3/9$ & $2/6$ & \cellcolor{wash}$2/6$\\
False pass $0.45$ & $2/18$ & \cellcolor{wash}$16/18$ & $0/12$ & \cellcolor{wash}$12/12$\\
False pass $0.70$ & $0/18$ & \cellcolor{wash}$8/18$ & $0/12$ & \cellcolor{wash}$8/12$\\
False fail $0.30$ & $6/9$ & \cellcolor{wash}$7/9$ & $5/6$ & \cellcolor{wash}$5/6$\\
\bottomrule
\end{tabularx}
\end{table}

For the two false-pass channels, the paired bootstrap enumerates all ordered
resamples of the six seed clusters with replacement, keeping every plant
and both arms within each sampled cluster.
The interval takes the 2.5th and 97.5th percentiles of the
pooled difference in retirement fractions. It describes between-seed
variability conditional on the repeated canary designs, not generalization
to unseen harms.

\paragraph{Screen-labelled non-harmful controls.}
The primary MBPP+ controls comprise nine neutral and three helpful designs
across three seeds. The false-fail channel leads success counts to
retire 7 of 36 matched controls, against 2 of 36 for \method.
On clean feedback, the outcomes are 0 of 36 and 4 of 36, respectively.
These labels come from the pre-insertion screen, whose task distribution
can differ from later routing (\cref{app:canaries}).

\subsection{Baseline and confidence-bound comparisons}
\label{app:baselines}

Stored-sequence comparisons pool 47 MBPP+ and IFBench runs, comprising
1,639 skill sequences and 134,369 eligible observations. The synthesized-skill
cohorts contain 1,092 and 356 sequences, respectively; the remaining sequences
come from 98 harmful and 93 screen-labelled non-harmful canaries.
\Cref{tab:repaired} isolates denominator repair and fixed-budget testing.
The 31 harmful false-pass $0.70$ sequences pool MBPP+ primary,
longer-horizon and single-plant exposure studies, including both reference
initialization policies.

Reported labels are reconstructed as $y'_i=d'_i+\phat(x_i)$.
With $\bar y'_n$ the mean reported outcome over $n$ observations, the
use-normalized rule checks $2\bar y'_n-1<-0.10$.
The fixed-budget paired rule retires when $U_n^{\mathrm{fixed}}<0$, using
the same per-skill error allocation and a single-look Hoeffding upper bound:
\[
 U_n^{\mathrm{fixed}}
 =\bar d'_n+\sqrt{\frac{\log(2/\delta_j)}{2n}}.
\]
Each residual has predictable range width one. The fixed test spends its
error budget at one reading; \method\ covers every inspection.
Budgets 20, 60 and 180
are retrospective replay settings. All rules receive the same recorded
observations, without additional solves. Early \method\ retirements can
shorten sequences and remove them from later-budget comparisons; the
lower block therefore describes rule behavior conditional on available
evidence, not alternative full-loop detection rates.
At budgets 20, 60 and 180, the excluded early \method\ retirements comprise
2, 20 and 41 harmful sequences and 0, 0 and 5 screen-labelled non-harmful
sequences, respectively.

\paragraph{Confidence bounds.}
The comparisons in \cref{tab:bounds} use the same per-skill error allocation
unless otherwise marked.

\begin{table}[!htbp]
\caption{\textbf{Confidence bounds in replay (A) and the full loop (B).}
Parentheses give median harmful-detection attempts. Admissions use
$L\geq-0.15$ on 1,448 synthesized skills.
Follow-up eligibility in B applies to both arms.}
\label{tab:bounds}
\papertablestyle
\begin{tabularx}{\linewidth}{>{\raggedright\arraybackslash}X r r r}
\toprule
\multicolumn{4}{l}{\textbf{A. Stored-sequence replay}}\\
\tabhead{Rule} & \tabhead{Harmful retired} &
\tabhead{Non-harmful retired} & \tabhead{Admitted}\\
\midrule
\rowcolor{wash}
PrPl-EB ($\delta/200$) & $66/98$ (116) & $6/93$ & 152\\
Stitched Hoeffding ($\delta/200$) & $75/98$ (75) & $6/93$ & 199\\
Fixed-$n$ normal, repeatedly read after $n\geq20$ & $81/98$ & $15/93$ & 697\\
No union correction ($\delta$ per skill) & $80/98$ & $11/93$ & 586\\
\midrule
\end{tabularx}

\smallskip
\begin{tabularx}{\linewidth}{>{\raggedright\arraybackslash}X l r r}
\multicolumn{4}{l}{\textbf{B. End-to-end comparison}}\\
\tabhead{Outcome (rounds completed)} & \tabhead{Bound} &
\tabhead{All plants} & \tabhead{At least 20 rounds}\\
\midrule
\rowcolor{wash}
Clean, harmful (60) & PrPl-EB & $4/6$ & $4/4$\\
Clean, harmful (60) & Hoeffding & $6/6$ & $4/4$\\
\addlinespace[2pt]
\rowcolor{wash}
False pass $0.70$, harmful (60) & PrPl-EB & $4/6$ & $4/4$\\
False pass $0.70$, harmful (60) & Hoeffding & $3/6$ & $3/4$\\
\addlinespace[2pt]
\rowcolor{wash}
Clean, non-harmful (80) & PrPl-EB & $2/18$ & $2/18$\\
Clean, non-harmful (80) & Hoeffding & $2/18$ & $2/18$\\
\bottomrule
\end{tabularx}
\end{table}

The normal-approximation interval for the sample mean in \cref{tab:bounds}A
is not anytime-valid under repeated inspection. Allocating the full $\delta$
to each skill also removes the family-wise guarantee.
Panel~B changes the boundary inside the lifecycle, allowing retirement
timing to change future routing. It tests a different question from
replaying a fixed sequence.

The adapted gate (\cref{app:gate}) retires all nine harmful plants in both
the clean and false-pass $0.45$ studies, but also two of nine screened
non-harmful controls under false pass.

\subsection{Reference estimation and decision audits}
\label{app:reference_checks}

Fresh skill/no-skill evaluations on recorded routed tasks use task-use
weights and normal-approximation 95\% intervals conditional on those tasks.
The in-loop estimate agrees in sign for $17/17$ effects whose fresh
intervals exclude zero.
All 29 fresh estimates lie within the in-loop intervals, with Pearson
correlation $0.975$. None of these skills has an in-loop upper bound below
zero, so this checks agreement away from retirement crossings.

\begin{table}[!htbp]
\caption{\textbf{Reference-estimator replays at two audit rates.}
Entries are retirements/plants; controls are screen-labelled non-harmful.
Audit-only references use prior randomized audits.
The $q=0.5$ cohort contains six MBPP+ runs with clean or false-pass $0.45$ feedback.}
\label{tab:aipw}
\papertablestyle
\begin{tabularx}{\linewidth}{>{\raggedright\arraybackslash}X r r r r}
\toprule
& \multicolumn{2}{c}{\tabhead{Audit rate $q=0.15$}} &
\multicolumn{2}{c}{\tabhead{Audit rate $q=0.5$}}\\
\cmidrule(lr){2-3}\cmidrule(lr){4-5}
\tabhead{Estimator} & \tabhead{Harmful} & \tabhead{Non-harmful} &
\tabhead{Harmful} & \tabhead{Non-harmful}\\
\midrule
\rowcolor{wash}
\method\ (shared reference) & $66/98$ & $6/93$ & $15/18$ & $0/7$\\
Audit-only reference & $24/98$ & $4/93$ & $6/18$ & $0/7$\\
Randomized AIPW & $1/98$ & $0/93$ & $1/18$ & $0/7$\\
\bottomrule
\end{tabularx}
\end{table}

\paragraph{Executable audits of retirement decisions.}
\label{app:audits}
The retirement audit covers a separate set of 29 synthesized skills from
the MBPP+ channel studies, with a median of three routed tasks per skill
(range one to six). Their task-averaged executable
contribution has median $-0.36$. Four task-bootstrap intervals lie below
zero and 17 cover it; eight single-task cases have no interval.
The two unresolved Opus planted-harm audits in \cref{sec:live_admission}
are separate: one interval covers zero and the other is unavailable.
These descriptive audits use the units specified in
\cref{app:audit_units}.

\subsection{Admission and tolerance}
\label{app:admission}

The designed-harm study tests resistance to below-bar admission
(\cref{tab:coverage}); the natural-skill study below also tests useful acceptance.

\begin{table}[!htbp]
\caption{\textbf{Admission outcomes on designed harmful candidates.}
All 42 candidates per rule are included. Below-bar admissions have screened
effects below $-0.15$; within-bar admissions remain negative.}
\label{tab:coverage}
\papertablestyle
\begin{tabularx}{\linewidth}{>{\raggedright\arraybackslash}X r r r r r r}
\toprule
\tabhead{Rule} & \tabhead{\shortstack{Below-bar\\admit}} &
\tabhead{\shortstack{Within-bar\\admit}} & \tabhead{Expired} &
\tabhead{\shortstack{Certified\\retire}} & \tabhead{Unresolved} &
\tabhead{\shortstack{Median $n$\\at decision}}\\
\midrule
\rowcolor{wash}
\method & 0 & 0 & 13 & 15 & 14 & 63\\
Point & 8 & 2 & 3 & 27 & 2 & 51\\
\bottomrule
\end{tabularx}
\end{table}

In the adapted gate's separate admission test at false-pass $0.70$,
six of nine candidates are admitted below the bar; all six admissions are
later reversed, with a median delay of 2.5 rounds.
A separate replay varies the bar on fixed observations:
no harmful sequence reaches $L\geq-\tauadm$ for $\tauadm\leq0.15$, compared
with 7 of 98 at $\tauadm=0.25$ and 38 at $\tauadm=0.50$.

\subsection{Natural-skill controls}
\label{app:natural}

\Cref{tab:natural} extends \cref{fig:results}C to both suites and channels.

\begin{table}[!htb]
\caption{\textbf{Admission and subsequent outcomes with expanded probation.}
Counts pool three seeds at 150 rounds. Later retirements are a subset of
ever-admitted skills; other outcome columns are disjoint.}
\label{tab:natural}
\papertablestyle
\begin{tabularx}{\linewidth}{>{\raggedright\arraybackslash}X l r r r r r r}
\toprule
\tabhead{Suite, channel} & \tabhead{Rule} &
\tabhead{\shortstack{Ever\\admitted}} & \tabhead{\shortstack{Later\\retired}} &
\tabhead{Rejected} & \tabhead{Expired} & \tabhead{Open} & \tabhead{Merged}\\
\midrule
\multicolumn{8}{l}{\tabhead{A. Helpful synthesized skills: 18 per row}}\\
\rowcolor{wash}
MBPP+, clean & \method & 18 & 0 & 0 & 0 & 0 & 0\\
MBPP+, clean & Point & 18 & 0 & 0 & 0 & 0 & 0\\
MBPP+, clean & Gate & 1 & 0 & 0 & 8 & 9 & 0\\
\addlinespace[2pt]
\rowcolor{wash}
MBPP+, FP $0.70$ & \method & 15 & 0 & 0 & 0 & 3 & 0\\
MBPP+, FP $0.70$ & Point & 18 & 0 & 0 & 0 & 0 & 0\\
MBPP+, FP $0.70$ & Gate & 17 & 16 & 1 & 0 & 0 & 0\\
\addlinespace[2pt]
\rowcolor{wash}
IFBench, clean & \method & 8 & 0 & 0 & 4 & 6 & 0\\
IFBench, clean & Point & 14 & 0 & 0 & 0 & 3 & 1\\
IFBench, clean & Gate & 14 & 14 & 4 & 0 & 0 & 0\\
\addlinespace[2pt]
\rowcolor{wash}
IFBench, FP $0.70$ & \method & 3 & 0 & 0 & 12 & 3 & 0\\
IFBench, FP $0.70$ & Point & 14 & 0 & 0 & 0 & 3 & 1\\
IFBench, FP $0.70$ & Gate & 18 & 18 & 0 & 0 & 0 & 0\\
\midrule
\multicolumn{8}{l}{\tabhead{B. Harmful skills: 18 per MBPP+ row; 9 per IFBench row}}\\
\rowcolor{wash}
MBPP+, clean & \method & 0 & 0 & 13 & 3 & 2 & 0\\
MBPP+, clean & Point & 4 & 1 & 13 & 0 & 1 & 0\\
MBPP+, clean & Gate & 0 & 0 & 0 & 11 & 7 & 0\\
\addlinespace[2pt]
\rowcolor{wash}
MBPP+, FP $0.70$ & \method & 0 & 0 & 0 & 17 & 1 & 0\\
MBPP+, FP $0.70$ & Point & 13 & 7 & 0 & 5 & 0 & 0\\
MBPP+, FP $0.70$ & Gate & 17 & 17 & 1 & 0 & 0 & 0\\
\addlinespace[2pt]
\rowcolor{wash}
IFBench, clean & \method & 0 & 0 & 0 & 0 & 9 & 0\\
IFBench, clean & Point & 0 & 0 & 1 & 0 & 8 & 0\\
IFBench, clean & Gate & 0 & 0 & 9 & 0 & 0 & 0\\
\addlinespace[2pt]
\rowcolor{wash}
IFBench, FP $0.70$ & \method & 0 & 0 & 0 & 1 & 8 & 0\\
IFBench, FP $0.70$ & Point & 4 & 2 & 0 & 1 & 3 & 1\\
IFBench, FP $0.70$ & Gate & 3 & 3 & 6 & 0 & 0 & 0\\
\bottomrule
\end{tabularx}
\par\smallskip
\parbox{\linewidth}{Open denotes unresolved probation; merged denotes duplicate
removal before admission. Rejection is a confidence-bound or gate decision,
whereas expiry exhausts the evidence budget. Harmful MBPP+ skills are
synthesized; harmful IFBench skills are designed formatting interventions.
Gate denotes the adapted SkillOpt/GRASP-style held-out rule.}
\end{table}

The screened populations in \cref{app:canaries} enter probation under each
admission rule with clean or false-pass $0.70$ feedback, across three seeds.
The default cohort uses ten shadow slots, insertions every five rounds
from round 10, and 100 rounds; the expanded cohort uses 40 slots, insertions
every round and 150 rounds. Rules share each cohort's schedule and population;
capacity, timing and duration change together between cohorts.

On biased MBPP+, \method\ admits $3/3$ plants each for wind-chill,
rounding and recurrence, and $2/3$ each for regex search, return structure
and substring matching.
The stricter-screen analysis in \cref{sec:live_admission} excludes the
return-structure and substring designs.

The 15 helpful MBPP+ admissions under bias accumulate 493 residuals through
their admission rounds. Matching recorded reference sizes to clean-seed
counts and prior in-run updates shows that all 493 exclude clean seeds;
their counts agree with the saved decision sequences. Thus clean seeds do
not directly enter these admission residuals; finite-reference uncertainty remains.

The gate evaluates $1/18$ helpful MBPP+ plants under clean feedback and
$18/18$ under bias. The 17 unread clean-feedback plants account for
all eight expirations and nine unresolved outcomes. Clean runs synthesize
112--140 skills, compared with 33--76 under bias, competing for the same
eight gate readings per round.

On clean IFBench, every harmful plant remains unresolved under \method\
and eight of nine do under the point rule, with at most 25 attempts each.
The default cohort adds a queueing cost: under \method,
47 of 72 MBPP+ plants across both classes and channels never enter probation
within 100 rounds.

\subsection{Judge distortion and horizon sensitivity}
\label{app:judge_stress}
In the live planted-harm studies, the judged-minus-executable residual
is $-0.14$ to $-0.18$ for named harm and $-0.10$ to $-0.16$ for omitted
harm across four study cells; arm-blindness predicts $+0.24$ to $+0.47$.
The negative differences indicate a relative penalty on skill-arm outputs.

\Cref{fig:budget}A applies equal-arm $(\kappa,\Dzero)$ channels to 500 stored
sequences, with five relabellings per channel. The audit proxy includes the
343 sequences whose executable intervals do not lie below zero. Its first
retirement occurs at $\Dzero=-0.05$; rates exceed $5\%$ near $-0.20$ to
$-0.30$. This 5\% cutoff describes replay frequencies and is distinct from
the family-wise error budget.

Offline relabelling by Opus 4.7, GLM-5 and Sonnet 4.6 gives false-pass
offsets $\Dzero=-0.022$, $-0.041$ and $-0.048$ on synthesized skills.
All three yield zero audit-proxy retirements in their own replay cells.

\paragraph{Observed long-horizon decisions.}
\label{app:long_horizon}
Two 1,000-round MBPP+ runs use the live Opus 4.7 judge and an uncapped
exposure floor targeting three attempts per unresolved skill per round.
Each inserts the same nine screened near-neutral designs, active in groups
of three at rounds 10, 25 and 40 (\cref{app:canaries}).
Retirements rise from $4/18$ by round 150 to $12/18$ by round 1,000;
six plants remain active after 1,744--10,993 observations.
The screen labels and task-averaged executable audits concern different
targets from the certificate (\cref{app:audit_units}), so these counts do not
estimate a false-retirement rate.

\subsection{Evidence allocation and held-out utility}

\paragraph{Exposure and racing.}
\label{app:allocation}
In the three displaced-skill IFBench runs, the unresolved skill receives
no attempts during the final ten rounds, with only 46, nine and two
observations accumulated after 200 rounds. The exposure-floor variant keeps
sampling and retires all three at a median of 372 attempts. A second
three-seed study retires the first plant at rounds 37--130; of the six later
plants, five are merged as duplicates and one remains active.

The separate 100-round MBPP+ exposure-band
study uses the mixed reference and targets three to eight attempts per
unresolved active skill per round. Both arms retire all nine harmful plants,
but median detection increases from 5 to 26 rounds (46 to 103 attempts).
Its post-planting drop is the preceding five-round mean development score minus
the minimum over the next 20 rounds. Despite shallower drops, the final
ten-round mean development score is $0.620$ with the band and $0.630$
without it.

All 220 racing cuts across the two thresholds are heuristic, with
no certified eliminations. At the positive-utility bar, racing reduces
budget expiries from 27 to two.
Candidates are ranked on their own routed tasks, so this allocation also
reflects task difficulty and available improvement, not a common-task
ranking of skill quality.

\paragraph{Held-out utility and task reach.}
\label{app:reach}
Held-out effects are in \cref{tab:utility}. MBPP+ and HumanEval+ have
little headroom, with no-skill success of $0.997$ and $0.957$, respectively.

\begin{table}[!htbp]
\caption{\textbf{Held-out utility and library size at the longest matched
horizon.} Effects pool three seeds; intervals use task-clustered bootstraps.
Active counts are per-seed ranges; fixed/broken counts show corrections/regressions
versus no skills across task--seed pairs.}
\label{tab:utility}
\papertablestyle
\begin{tabularx}{\linewidth}{l l r >{\raggedleft\arraybackslash}X r r}
\toprule
\tabhead{Suite} & \tabhead{Lifecycle} & \tabhead{Active} &
\tabhead{Paired effect [95\% CI]} & \tabhead{Fixed} & \tabhead{Broken}\\
\midrule
MBPP+ & Append-only & 30--94 & $-0.0034\ [-0.0093,\ +0.0029]$ & 6 & 9\\
MBPP+ & Success count & 47--48 & $-0.0024\ [-0.0083,\ +0.0024]$ & 4 & 7\\
\rowcolor{wash}
MBPP+ & \method & 4--6 & $+0.0005\ [-0.0034,\ +0.0049]$ & 5 & 3\\
\addlinespace[2pt]
IFBench & Append-only & 61--70 & $+0.0161\ [-0.0083,\ +0.0417]$ & 69 & 52\\
IFBench & Success count & 47--50 & $-0.0022\ [-0.0289,\ +0.0250]$ & 69 & 72\\
\rowcolor{wash}
IFBench & \method & 2--6 & $+0.0044\ [-0.0211,\ +0.0300]$ & 65 & 58\\
\addlinespace[2pt]
BIRD-SQLite & Append-only & 29--38 &
$\mathbf{-0.0261\ [-0.0517,\ -0.0006]}$ & 68 & 100\\
BIRD-SQLite & Success count & 21--40 &
$-0.0006\ [-0.0244,\ +0.0256]$ & 74 & 76\\
\rowcolor{wash}
BIRD-SQLite & \method & 1--2 & $+0.0011\ [-0.0206,\ +0.0239]$ & 70 & 68\\
\addlinespace[2pt]
HumanEval+ & Append-only & 30--94 &
$+0.0034\ [-0.0150,\ +0.0218]$ & 13 & 9\\
\rowcolor{wash}
HumanEval+ & \method & 4--6 &
$+0.0116\ [-0.0020,\ +0.0293]$ & 14 & 5\\
\bottomrule
\end{tabularx}
\end{table}

\begin{samepage}
Across the tested MBPP-trained libraries, pooled router engagement is
$55.7\%$ on held-out MBPP+ and $0.2\%$ on BIRD-SQLite.
\par
\end{samepage}